\documentclass[letterpaper]{article} 
\usepackage[ccby]{aaai2027}  

\usepackage{amsmath}
\usepackage{amssymb}
\usepackage[hyphens]{url}  
\usepackage{graphicx} 
\usepackage{natbib}  
\usepackage{caption} 
\usepackage{algorithm}
\usepackage{algorithmic}

\usepackage{newfloat}
\usepackage{listings}
\DeclareCaptionStyle{ruled}{labelfont=normalfont,labelsep=colon,strut=off} 
\floatstyle{ruled}
\newfloat{listing}{tb}{lst}{}
\floatname{listing}{Listing}

\usepackage{booktabs}
\usepackage{multirow} 

\title{CS-JEPA: Cross-Sweep Latent Predictive Self-Supervision for Label-Efficient and Domain-Robust Blind Sweep Obstetric Ultrasound}
\author{
    Bishram Acharya\textsuperscript{\rm 1},
    Prasiddha Bhandari\textsuperscript{\rm 1},
    Nishant Luitel\textsuperscript{\rm 1},
    Bishesh Khanal\textsuperscript{\rm 1,\rm 2}
}
\affiliations{
    \textsuperscript{\rm 1}Nepal Applied Mathematics and Informatics Institute for Research (NAAMII), Nepal\\
    \textsuperscript{\rm 2}International Institute of Information Technology Hyderabad, India\\
    \{bishram.acharya, prasiddha.bhandari, nishant.luitel, bishesh.khanal\}@naamii.org.np
}

\begin{document}

\maketitle

\begin{abstract}

Blind Sweep Obstetric Ultrasound (BSOU) videos combined with Artificial Intelligence (AI) offer a promising approach to expanding access to obstetric imaging in low-resource settings. Supervised learning methods have demonstrated strong performance on clinically relevant tasks, motivating the collection of several expert-labeled BSOU datasets. However, as BSOU research and deployment continue to evolve - with new handheld devices, acquisition protocols, clinical tasks, and patient populations - models increasingly encounter distribution shifts that often require collecting and annotating new datasets for adaptation, an expensive and time-consuming process. Label efficiency and domain robustness therefore remain major challenges for scaling BSOU AI systems. Self-supervised learning (SSL) addresses this challenge by learning transferable representations from abundant unlabeled videos. Among SSL approaches, Video Joint-Embedding Predictive Architectures (V-JEPA) have shown promising performance for medical ultrasound. However, existing adaptations treat each video independently, overlooking a valuable self-supervisory signal inherent to BSOU: multiple sweep videos acquired from the same patient image the same fetus from different probe trajectories. To exploit this structure, we propose Cross-Sweep JEPA (CS-JEPA), a domain-specific adaptation of V-JEPA that learns to predict a shared patient-level representation from a single sweep. We hypothesize that this objective encourages representations that preserve consistent fetal anatomy while suppressing sweep-specific variation, improving both label efficiency and robustness to geographic, cohort and acquisition shifts. We pretrain CS-JEPA on 42,290 BSOU videos from 7,705 studies, representing the first large-scale V-JEPA pretraining on BSOU. Across four downstream tasks, CS-JEPA consistently outperforms competitive baselines under multiple annotation budgets and demonstrates superior zero-shot and few-shot transfer across cohorts collected on different continents using different acquisition protocols.

\end{abstract}

\begin{links}
    \renewcommand{\link}[2]{\par\textbf{#1} --- \pdfstartlink attr{/Border[0 0 0]} user{/Subtype/Link/A<</S/URI/URI(#2)>>}\url{#2}\pdfendlink}%
    \link{Code}{https://github.com/naamiinepal/cs-jepa}
\end{links}

\section{Introduction}

Pregnancy- and childbirth-related complications claimed approximately 260,000 maternal lives worldwide in 2023, with one death occurring nearly every two minutes \cite{WHO2025maternal}. 
This burden falls disproportionately on low- and lower-middle-income countries (LMICs), which account for around 92\% of all maternal deaths \cite{WHO2025maternal}.
The disparity is driven primarily by unequal access to timely, high-quality maternal healthcare, including access to quality obstetric ultrasound service.
Many of the leading causes
of maternal and perinatal death including obstructed labor, hemorrhage, and
complications such as malpresentation, placenta previa, and multiple
gestation - are conditions for which timely obstetric ultrasound imaging enables early
diagnosis and intervention, and thus a reduction in mortality
\cite{Wiafe11}.

Obstetric ultrasound service in LMICs has historically been limited by expensive equipment, inadequate infrastructure, and a shortage of trained sonographers and radiologists. 
With low-cost handheld ultrasound devices becoming increasingly available \cite{Britton19}, the lack of expert operators has emerged as the primary bottleneck.

Task-shifting to nurses and midwives has been explored as an alternative to
overcome the shortage of experts \cite{Abrokwa22}. 
However, quality obstetric scanning is challenging, since it requires both sophisticated probe navigation for acquisition and interpretation of non-trivial images and clips. 
Separating acquisition from interpretation, blind sweep protocols \cite{DeStigter11} were proposed that drastically simplify the acquisition to be done by non-experts while leaving the interpretation for experts situated remotely. 
The acquisition consists of non-experts ``sweeping'' the probe in a relatively simple predetermined set of trajectories over the patient's abdomen without ever looking at the live feedback screen, hence ``blind sweeps''. 
While this allowed minimally trained operators to perform what has been termed as Blind Sweep Obstetric Ultrasound
(BSOU) \cite{pmlr-v315-bhandari26a}, this could not scale because: they required remote experts to interpret the
scans who are both scarce and already overburdened, BSOU videos contained information spread across clips in non-traditional way that were difficult for experts to interpret and the videos may not necessarily contain all the required information as the acquisition is not adaptive to the fetal position.

A promising direction in recent years has been the automatic interpretation of BSOU videos using artificial intelligence (AI) methods \cite{vandenHeuvel19,Gomes22,Pokaprakarn22}. Some of these approaches have even outperformed expert operators on specific tasks such as gestational age estimation \cite{Gomes22}. Existing work has primarily focused on supervised deep learning using newly collected or curated labeled datasets \cite{Self22,Pokaprakarn22}. However, BSOU is a rapidly evolving field. New handheld ultrasound devices, acquisition protocols, clinical tasks, and deployment settings continue to emerge, introducing substantial distribution shifts across devices, protocols, patient populations, and healthcare environments. Adapting supervised models to these changes typically requires collecting and annotating new datasets.
Consequently, current BSOU models face two major challenges that limit their scalability. First, they rely heavily on large volumes of expert-annotated data. Labels for gestational age, fetal presentation, placental location, and other obstetric findings are expensive to obtain, as they require highly trained clinicians whose time is already constrained by clinical responsibilities. Second, these models often require re-annotation and retraining whenever they are deployed in new domains, such as with different devices, imaging protocols, or patient populations. As BSOU continues to expand across diverse technologies and clinical settings, approaches that depend on repeatedly collecting large labeled datasets become increasingly difficult to scale.

Self-supervised learning (SSL) has emerged as a powerful paradigm for learning transferable visual representations from large collections of unlabeled data. Among recent SSL approaches, Joint-Embedding Predictive Architectures (JEPAs) learn representations by predicting latent embeddings of masked regions rather than reconstructing pixels, producing semantically meaningful features that transfer well across downstream tasks \cite{assran2023ijepa,bardes2024vjepa}. Motivated by the success of V-JEPA in video representation learning, recent studies have begun adapting it to ultrasound videos \cite{munim2026echojepalatentpredictivefoundation,ellis2026self}, demonstrating the promise of latent predictive learning for medical video analysis.
However, existing V-JEPA approaches largely treat medical videos as generic video collections, overlooking domain-specific acquisition structures that can provide powerful self-supervisory signals. In BSOU, each examination consists of multiple sweeps acquired from different probe trajectories over the same fetus. Although these sweeps differ substantially in viewpoint and appearance, they share the same underlying anatomy and physiology. This multi-sweep acquisition protocol naturally provides complementary views of the same subject, offering supervision that is unavailable in conventional video datasets.

To exploit this structure, we propose Cross-Sweep JEPA (CS-JEPA), a domain-specific adaptation of V-JEPA for BSOU. Instead of learning solely through masked prediction within individual sweeps, CS-JEPA learns to predict a patient-level representation shared across all sweeps from a single input sweep. We hypothesize that our proposed objective favours keeping information shared across a patient's sweeps, such as fetal anatomy while suppressing sweep-specific noise, yielding representations that need fewer labels and transfer better across devices, protocols and cohorts.
Our contributions are fourfold:
(i) We propose CS-JEPA, a novel cross-sweep predictive objective that leverages the multi-sweep acquisition structure unique to BSOU for self-supervised representation learning.
(ii) Our work is the first to exploit domain-specific acquisition structure for V-JEPA, moving beyond generic video pretraining strategies for medical imaging.
(iii) We present the first large-scale V-JEPA pretraining study on BSOU videos, comprising 7,705 studies and 42,290 sweep videos.
(iv) We demonstrate consistent improvements across four clinically relevant downstream tasks, multiple annotation budgets, and challenging cross-domain evaluations, including strong zero-shot and few-shot generalization across cohorts from different continents acquired using different sweep protocols.

\section{Related Work}

\subsection{AI in BSOU}

\cite{Pokaprakarn22} developed AI models for gestational age estimation while \cite{Gomes22} developed methods for AI based gestational age as well as fetal malpresentation classification, even outperforming expert sonographers on gestational age prediction task. Other notable works include placenta localisation \cite{Schilpzand22,Gleed23}, adaptive frame selection \cite{Akumu25}, and quality assessment \cite{pmlr-v315-bhandari26a}.

\subsection{JEPA in Healthcare}

JEPA, introduced by \cite{lecun2022path}
and instantiated for images by I-JEPA \cite{assran2023ijepa} and for video by V-JEPA
\cite{bardes2024vjepa}, predict masked content in latent rather than pixel space which is an
attractive property for medical imaging, where pixel reconstruction wastes capacity
on modality-specific noise instead of anatomical structure. Ultrasound imaging is a
natural fit, since its low signal-to-noise ratio, speckle, and
artefacts make pixel-reconstruction objectives brittle.
Recent works build on this: \cite{ellis2026self} adapt V-JEPA to cardiac
ultrasound segmentation with a 3D localisation auxiliary task, US-JEPA \cite{radhachandran2026usjepa} replaces the unstable
EMA teacher with a frozen domain-specific one, and EchoJEPA \cite{munim2026echojepalatentpredictivefoundation} scales
the approach to an echocardiography video foundation model.

Using several images of the same patient has been explored in contrastive learning: MICLe~\cite{azizi2021big} and MedAug~\cite{vu2021medaug}.
However, no previous work has explored improving naive V-JEPA by exploiting multi-view videos of the target anatomy in medical imaging.

\section{Methodology}

\begin{figure*}[t]
\centering
\includegraphics[width=\textwidth]{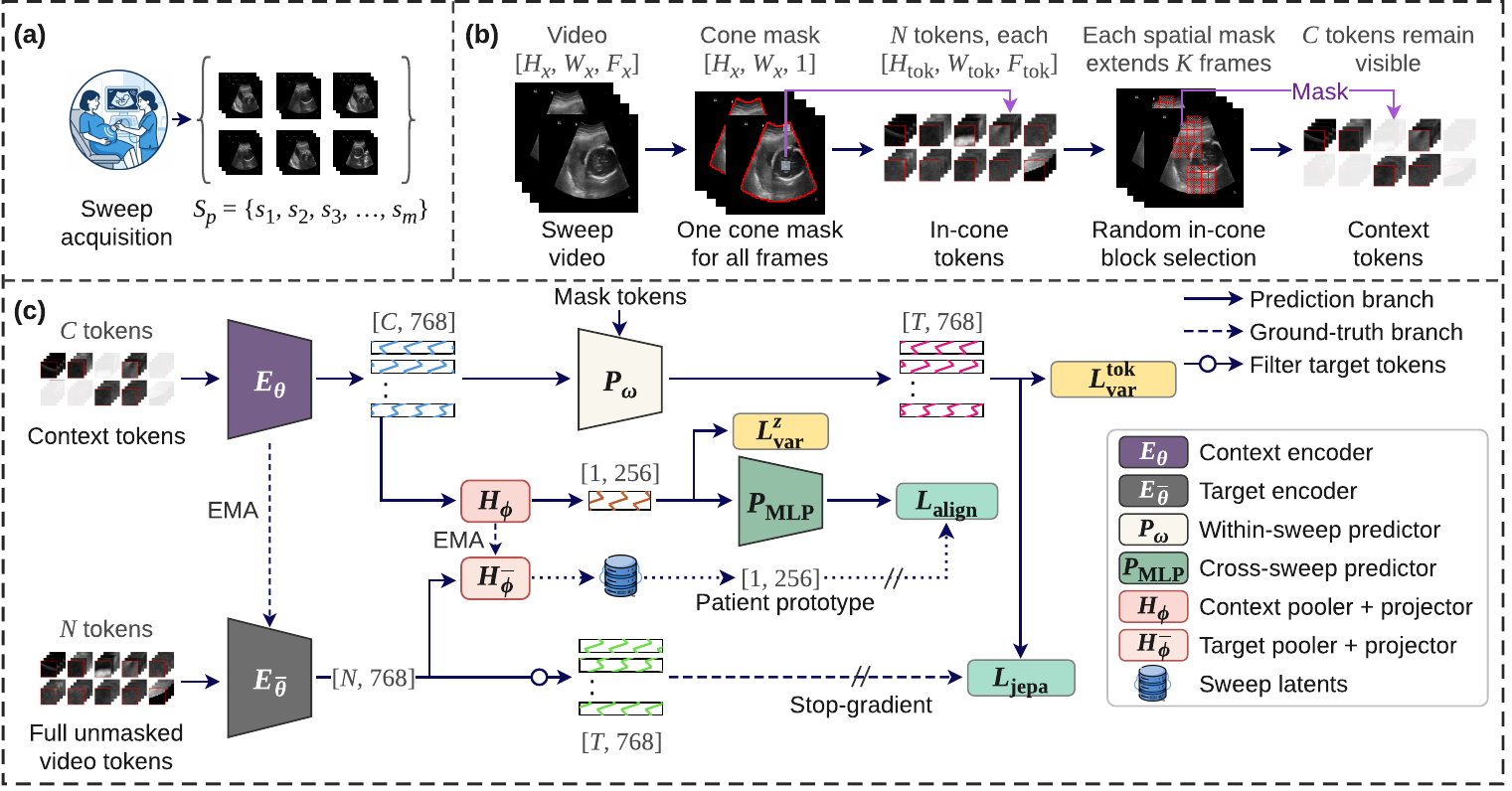}
\caption{CS-JEPA Overview. (a) An operator acquires $m$ sweep videos of a pregnant patient, where $m$ is determined by the specific blind sweep protocol. (b) An overview of the masking operation used to separate context and target tokens. (c) The proposed CS-JEPA architecture. In addition to predicting the masked block's latents, the model introduces a secondary objective: predicting a patient-level prototype using the context of a complementary sweep excluded from the prototype's construction.}
\label{fig:method_diag}
\end{figure*}

\subsection{Preliminaries: V-JEPA}
\label{sec:vjepa}

V-JEPA is a latent masked-prediction model that learns video representations by predicting the latent representations of masked video regions from the visible context. Unlike pixel-level reconstruction methods, which require the model to recover low-level appearance details, V-JEPA operates in the latent space and learns to capture high-level semantic and spatiotemporal structures in the video.
Given a video input($x$), a subset of spatiotemporal regions is masked and the remaining visible regions are provided to a context encoder. The video input is also passed to a target encoder, but without applying any masking.
The \textbf{context encoder} $E_\theta$ produces representations from the visible tokens, which are then used to predict the representations of the masked regions generated by the \textbf{target encoder} $E_{\bar\theta}$.

$E_\theta$ and $E_{\bar\theta}$ share the same architecture.
$E_{\bar\theta}$ is not trained by gradient descent but is an exponential moving average
(EMA) of $E_\theta$, updated each step as
$\bar\theta \leftarrow \tau\,\bar\theta + (1-\tau)\,\theta$, with $\tau$ following a cosine
schedule.

\subsubsection{Latent Prediction Loss.} The context encoder encodes the visible tokens,
$z^{\mathrm{ctx}} = E_\theta(x \odot \text{visible})$, where $\odot$ selects the
visible (unmasked) token subset. A \textbf{predictor}
$P_\omega$ receives the context tokens together with learnable mask tokens at the
masked positions and predicts the target-encoder representations there. With
$\hat{z}_j = P_\omega(z^{\mathrm{ctx}})_j$ and
$\bar{z}_j = E_{\bar\theta}(x)_j$ at each masked position $j$, the objective is a
smooth-$\ell_1$ regression in latent space,
\begin{equation}
\mathcal{L}_{\mathrm{jepa}}
 = \frac{1}{|\mathcal{M}|}\sum_{j\in\mathcal{M}}
   \mathrm{smooth}_{\ell_1}\!\big(\hat{z}_j,\ \mathrm{sg}[\bar{z}_j]\big),
\end{equation}
where $\mathcal{M}$ is the masked set and $\mathrm{sg}[\cdot]$ is the
stop-gradient operator.

\subsubsection{Representation Collapse and Its Defenses.} To avoid the trivial constant
solution, we keep the standard V-JEPA/BYOL~\cite{grill2020bootstrap} safeguards: target-branch
stop-gradient, an EMA target encoder, and predictor asymmetry, plus a VICReg-style \cite{bardes2022vicreg}
variance floor on the predicted tokens,
\begin{equation}
\mathcal{L}_{\mathrm{var}}^{\mathrm{tok}} =
\mathbb{E}\big[\,\mathrm{ReLU}(1-\sigma^{\mathrm{tok}})\,\big],
\end{equation}
where $\sigma^{\mathrm{tok}}$ is the per-dimension standard deviation of the predicted tokens.

\subsection{Problem Setup}

We consider a standardized blind-sweep ultrasound acquisition protocol. For each
patient $p$, an operator acquires a fixed number of predefined probe sweeps, each sweep following a prescribed start
location and trajectory. We denote the set of predefined sweep types by
\[
\mathcal{T} = \{t_1, t_2, \ldots, t_{|\mathcal{T}|}\}.
\]

Formally, let $\mathcal{S}_p \subseteq \mathcal{T}$ denote the set of sweeps
actually acquired for patient $p$. Each sweep
$t\in\mathcal{S}_p$ is a video, written $x_{p,t}$, which we take as the atomic
unit processed by the model. Each sweep is tokenized into a spatial-temporal grid comprising $N$ tokens.

Our objective is to learn
robust, general-purpose representations of the anatomy and temporal dynamics from unlabeled data, so that the model can be adapted efficiently
to a variety of downstream clinical tasks with relatively little labeled data.

\subsubsection{Temporal Span Masking.} V-JEPA represents a video as a sequence of spatio-temporal tokens, where each token corresponds to a small spatial patch aggregated over a short sequence of consecutive video frames. While vanilla V-JEPA applies masking independently at the token level, we instead group consecutive temporal tokens into temporal spans and apply a single mask across each span. Within every temporal span, we sample one large and one small rectangular block whose union defines the masked target tokens, while the remaining visible tokens form the context. A new mask is sampled independently for each temporal span, allowing the masked regions to vary over time while preserving temporal consistency within each span.

\subsubsection{Cone-Aware Masking.} (Fig.~\ref{fig:method_diag}b) Standard V-JEPA samples mask blocks over the entire image.
In ultrasound, however, much of the image lies outside the fan-shaped imaging cone and contains only dark background.
We therefore restrict mask sampling to within the ultrasound cone, preventing the model from learning the trivial task of predicting background pixels and instead focusing representation learning on anatomically meaningful regions.
Tokens outside the cone are excluded from both the context and the prediction loss.

\subsection{Cross-Sweep Predictive Objective}
\label{sec:crosssweep}

Standard V-JEPA reasons \emph{within} a single sweep video and never asks whether two sweeps of
the same patient induce any consistencies in representation due to their shared global semantics. In CS-JEPA, we add an
auxiliary objective that uses this signal: \emph{for a sweep $t$ of
patient $p$, predict the patient's representation as seen through the patient's
\textbf{other} sweeps (siblings).} Because no meaningful one-to-one correspondence is guaranteed between token locations across different sweeps of the same patient, we predict a pooled patient prototype rather than individual tokens. We hypothesize that this pushes the context encoder to ignore sweep-specific variations that are not predictable from one sweep to another,
 and incentivized to encode the underlying anatomy and dynamics which are shared across sweeps of the same patient. Rather than replacing V-JEPA's masked latent prediction objective, our cross-sweep objective complements it by refining the learned representations, and is optimized jointly with the original V-JEPA loss. 

\subsubsection{Patient Prototype Construction}
\label{sec:proto}

\paragraph{Pooling.} An \textbf{attentive pooler}
$H^{\mathrm{pool}}_\phi$  aggregates a sweep's token sequence into a single
sweep-level representation. A learnable query performs cross-attention over the
input tokens, restricting attention to tokens within
the ultrasound cone. The resulting representation is layer-normalized to obtain
$h\in\mathbb{R}^{768}$. A projector
$H^{\mathrm{proj}}_\phi:\mathbb{R}^{768}\!\to\!\mathbb{R}^{256}$ then maps this
representation into the latent space where patient prototypes are constructed.
The complete pooling module is defined as
$H_\phi = H^{\mathrm{proj}}_\phi\circ H^{\mathrm{pool}}_\phi$.

We use two asymmetric branches. The context/\emph{online} branch operates on the
\textbf{context (visible) tokens} of the current sweep. These tokens are
aggregated using the trainable attentive pooler and projector to get online projection($z^{\mathrm{on}}$):
\begin{equation}
z^{\mathrm{on}} = H_\phi(z^{\mathrm{ctx}}).
\label{eq:online}
\end{equation}
The \emph{target} branch operates on the \textbf{full token sequence} generated
by the EMA encoder $E_{\bar\theta}$. It uses an EMA copy of the pooler and
projector, denoted jointly as $H_{\bar\phi}$, and its output is fully detached
from gradient updates:
\begin{equation}
z^{\mathrm{tg}} =\mathrm{sg}\big[H_{\bar\phi}(E_{\bar\theta}(x))\big].
\label{eq:target_proto}
\end{equation}

\paragraph{Leave-One-Sweep-Out Prototype.} For sweep $(p,t)$, the target prototype
is the mean of the bank entries of the same patient over all of its other
sweeps:
\begin{equation}
\boldsymbol{\pi}_{p,t}
  = \frac{1}{|\mathcal{S}_p|-1}
    \sum_{t'\in\mathcal{S}_p:\,t'\neq t} z^{\mathrm{tg}}_{(p,t')} .
\end{equation}
Averaging over the patient's
sibling sweeps also denoises the target, yielding a stable patient-level anchor. All studies used contain more than one sweep, ensuring it does not encounter a division-by-zero case.

\paragraph{Prototype Memory Bank.} Because a patient's sweeps are scattered across different mini-batches, we cache each sweep's latest target vector in a memory bank so a sweep's siblings are always available to form its prototype, without extra forward passes. We maintain a memory bank
$\mathcal{B}:(p,t)\mapsto z^{\mathrm{tg}}\in\mathbb{R}^{256}$, holding one target
vector per sweep, stored detached on CPU.

\subsubsection{Prototype Prediction Head.}
\label{sec:predhead}

A small \textbf{cross-sweep predictor} MLP,
$P_{\mathrm{MLP}}:\mathbb{R}^{256}\!\to\!\mathbb{R}^{256}$
predicts the patient prototype from the online sweep representation, and the cross-sweep
alignment loss is a smooth-$\ell_1$ regression over the sweeps in a batch
$\mathcal{N}$:
\begin{equation}
\mathcal{L}_{\mathrm{align}}
  = \frac{1}{|\mathcal{N}|}\sum_{i\in\mathcal{N}}
    \mathrm{smooth}_{\ell_1}\!\big(P_{\mathrm{MLP}}(z^{\mathrm{on}}_i),\
    \mathrm{sg}[\boldsymbol{\pi}_{p_i,t_i}]\big).
\end{equation}

\subsubsection{Combined Objective and Loss Weighting.}
\label{sec:combined}

We  
add a VICReg variance floor on the online projections, computed per
dimension across the batch to avoid collapse:
\begin{equation}
\mathcal{L}_{\mathrm{var}}^{z}
  = \frac{1}{d}\sum_{k=1}^{d}
    \mathrm{ReLU}\!\Big(1 - \sqrt{\mathrm{Var}_{\mathrm{batch}}(z^{\mathrm{on}}_{\cdot,k}) + \epsilon}\Big),
\end{equation}
where $\epsilon$ is a small constant for numerical stability.

 The full
training objective is
\begin{equation}
\mathcal{L}
 = \mathcal{L}_{\mathrm{jepa}}
 + \lambda_{\mathrm{tok}}\,\mathcal{L}_{\mathrm{var}}^{\mathrm{tok}}
 + \lambda_{v}\,\mathcal{L}_{\mathrm{var}}^{z}
 + \lambda_{a}\,\mathcal{L}_{\mathrm{align}}.
\end{equation}
Our setup uses $\lambda_{a}{=}0.0075$, chosen by the gradient-share criterion below.

\subsubsection{Balancing Cross-Sweep Against Within-Sweep Learning.} Raw loss values alone can be misleading, since a numerically small loss may still produce large parameter updates. 
The encoder is ultimately driven by gradient magnitudes rather than loss magnitudes.
We therefore monitor the two objectives at their common backpropagation point, the
context-encoder output, by computing
$\|\partial\mathcal{L}_{\mathrm{jepa}}/\partial z^{\mathrm{ctx}}\|$ and
$\|\partial(\lambda_a\mathcal{L}_{\mathrm{align}})/\partial z^{\mathrm{ctx}}\|$
and reporting the \textbf{align gradient share}. We tune $\lambda_a$ so that this
share sits in the $0.2$--$0.3$ range, i.e.\ the cross-sweep
signal acts as a minority force that \emph{refines} rather than destabilizes
V-JEPA.

\subsection{Downstream Adaptation}
\label{sec:downstream}

After pretraining we retain the EMA encoder for the video representation. We adapt it
with a lightweight \emph{partial-finetuning} recipe: the encoder is frozen except
for its last $K$ transformer blocks and final layer norm, and a learnable
\textbf{attentive-probe} head is trained on top. The probe is a single learnable
query token that cross-attends (full query--key--value attention) over all patch
tokens of a sweep, followed by a two-layer MLP with a residual connection and a linear
output layer.

We evaluate four patient-level targets. \emph{Fetal Presentation (FP)}, \emph{Multiple Pregnancy (MP)} and
\emph{Placenta Location (PL)} are binary classification tasks, trained with
class-weighted cross-entropy; \emph{Gestational Age (GA)} is a regression task, trained
with an $\ell_1$ loss on standardized targets.

\subsubsection{Sweep$\rightarrow$Patient Aggregation.} Predictions are produced per
sweep, but labels and clinical decisions live at the patient level, so we
aggregate a patient's sweeps into a single prediction. For classification we take
a \textbf{majority vote} over the patient's sweeps, breaking ties by the highest
\emph{summed} class posterior (softmax probability); for regression we take the
\textbf{mean} of the sweep predictions.

\section{Datasets}

\subsection{Pretraining}
For pretraining, we utilised FAMLI2 dataset \cite{Pokaprakarn22} collected in USA and Zambia. We used 7,705 unique studies for pretraining stage of our model totaling 42,290 videos. The median number of sweeps per scan was 6.  
\subsection{Labeled Evaluation Set}

We evaluated our models on three labeled datasets (D1--D3), designed to assess both in-distribution performance and generalization across different acquisition protocols and populations. We ensured no data leakage from pretrain set to the labeled set. 

\textbf{D1 (FAMLI2 labeled set).} We use 1,000 labeled FAMLI2 studies for training. Test sets comprise 388 studies (2,113 videos) for gestational age estimation and 545 studies (2,974 videos) for fetal presentation and placental location classification.

\textbf{D2 (Cross-domain evaluation).} A separate private dataset of 429 labeled studies for fetal presentation classification. Unlike FAMLI2, D2 uses a 9-sweep protocol with reversed sweep trajectories and was collected on a different continent (Asia), enabling zero-shot evaluation across geographic, cohort and acquisition-protocol shifts without fine-tuning - simulating a real BSOU deployment challenge.

\textbf{D3 (Multiple-pregnancy dataset).} A separate private dataset collected on different continents (3 countries in Africa, 2 in Asia) using an 8-sweep protocol, containing both singleton and multiple-pregnancy scans, split 303/101/102 (train/val/test), of which only 100 studies are multiple pregnancies. To stabilize training, we add 25 multiple- and 103 singleton-pregnancy studies from D1 to the train/val splits, yielding 399/133/102 studies. The merged set remains class-imbalanced at roughly 4:1 singleton-to-multiple, reflecting natural prevalence.

\begin{table*}[t!]
\centering
{\small
\setlength{\tabcolsep}{5pt}
\begin{tabular}{lcccccc}
\toprule
& \multicolumn{2}{c}{100\%} & \multicolumn{2}{c}{50\%} & \multicolumn{2}{c}{20\%} \\
\cmidrule(lr){2-3}\cmidrule(lr){4-5}\cmidrule(lr){6-7}
Method & Macro F1 & Non-Ceph. F1 & Macro F1 & Non-Ceph. F1 & Macro F1 & Non-Ceph. F1 \\
\midrule
\citeauthor{Gomes22}$^\dagger$       & 85.79 $\pm$ 0.39 & 79.74 $\pm$ 0.79 & 81.19 $\pm$ 0.75 & 73.12 $\pm$ 0.95 & 59.85 $\pm$ 0.62 & 42.50 $\pm$ 2.10 \\
V-JEPA (OTS)$^\dagger$      & 85.12 $\pm$ 0.33 & 78.50 $\pm$ 0.46 & 79.85 $\pm$ 0.72 & 71.16 $\pm$ 1.15 & 65.79 $\pm$ 1.74 & 50.95 $\pm$ 3.51 \\
VideoMAE     & 89.93 $\pm$ 0.53 & 85.59 $\pm$ 0.77 & 85.41 $\pm$ 0.89 & 78.71 $\pm$ 1.22 & 73.78 $\pm$ 1.15 & 62.27 $\pm$ 1.80 \\
V-JEPA (Ours) & \underline{91.96 $\pm$ 0.37} & \underline{89.01 $\pm$ 0.53} & \underline{89.44 $\pm$ 0.58} & \underline{84.86 $\pm$ 0.92} & \underline{82.94 $\pm$ 1.31} & \underline{75.26 $\pm$ 2.13} \\
CS-JEPA (Ours)   & \textbf{94.22 $\pm$ 0.10} & \textbf{91.81 $\pm$ 0.11} & \textbf{91.03 $\pm$ 0.43} & \textbf{87.21 $\pm$ 0.70} & \textbf{86.75 $\pm$ 0.70} & \textbf{81.22 $\pm$ 1.11} \\
\bottomrule
\end{tabular}}
\caption{Patient-level fetal presentation classification performance (F1($\uparrow$), \%) across data budgets. Values are mean $\pm$ standard error (\%) over 3 seeds. \textbf{Bold} = best, \underline{underline} = second best. $\dagger$ indicates supervised models.}
\label{tab:fetal-presentation-patient}
\end{table*}

\begin{table*}[t!]
\centering
{\small
\setlength{\tabcolsep}{5pt}
\begin{tabular}{lcccc}
\toprule
& \multicolumn{2}{c}{F1 ($\uparrow$)} & \multicolumn{2}{c}{Detection (Pos.\ +) ($\uparrow$)} \\
\cmidrule(lr){2-3}\cmidrule(lr){4-5}
Method & Macro & Pos. & Sensitivity & Specificity \\
\midrule
\multicolumn{5}{l}{\emph{D2: fetal presentation (zero-shot); positive class = Non-Cephalic}} \\
\citeauthor{Gomes22}$^\dagger$      & 73.28 $\pm$ 0.18 & 57.52 $\pm$ 0.71 & 53.33 $\pm$ 1.40 & 90.92 $\pm$ 1.30 \\
V-JEPA (OTS)$^\dagger$ & 72.83 $\pm$ 1.00 & 55.38 $\pm$ 2.00 & 44.91 $\pm$ 3.71 & 95.21 $\pm$ 1.54 \\
VideoMAE   & 79.48 $\pm$ 3.09 & 67.32 $\pm$ 3.94 & 65.61 $\pm$ 3.73 & 92.81 $\pm$ 3.07 \\
V-JEPA (Ours)    & \underline{87.00 $\pm$ 0.38} & \underline{80.65 $\pm$ 0.53} & \underline{82.67 $\pm$ 2.15} & \underline{92.71 $\pm$ 1.77} \\
CS-JEPA (Ours) & \textbf{90.12 $\pm$ 0.44} & \textbf{84.63 $\pm$ 0.79} & \textbf{85.26 $\pm$ 1.52} & \textbf{95.41 $\pm$ 0.72} \\
\midrule
\multicolumn{5}{l}{\emph{D3: multiple pregnancy (few-shot, D1+D3); positive class = Multiple}} \\
\citeauthor{Gomes22}$^\dagger$      & 75.02 $\pm$ 1.38 & 59.66 $\pm$ 2.39 & 56.79 $\pm$ 3.27 & 91.51 $\pm$ 0.00 \\
V-JEPA (OTS)$^\dagger$ & 81.63 $\pm$ 1.28 & 70.04 $\pm$ 1.72 & 62.96 $\pm$ 2.14 & 95.60 $\pm$ 2.06 \\
VideoMAE   & 76.49 $\pm$ 1.73 & 61.58 $\pm$ 2.93 & 55.56 $\pm$ 3.70 & 93.71 $\pm$ 1.13 \\
V-JEPA (Ours)    & \underline{82.54 $\pm$ 1.32} & \underline{72.25 $\pm$ 1.85} & \underline{66.90 $\pm$ 2.45} & \underline{95.60 $\pm$ 0.83} \\
CS-JEPA (Ours) & \textbf{85.85 $\pm$ 1.62} & \textbf{76.93 $\pm$ 1.72} & \textbf{70.37 $\pm$ 2.28} & \textbf{96.86 $\pm$ 0.83} \\
\bottomrule
\end{tabular}}
\caption{Cross-domain generalization. \emph{D2} (fetal presentation) is zero-shot: no model saw D2 labels, only D1. \emph{D3} (multiple pregnancy) is few-shot, trained on D1+D3. Values are mean $\pm$ standard error (\%) over 3 seeds; the positive class for sensitivity/specificity is Non-Cephalic (D2) and Multiple (D3). \textbf{Bold} = best, \underline{underline} = second best. $\dagger$ indicates supervised models.}
\label{tab:cross-demography}
\end{table*}

\section{Experiments}

\subsection{Downstream Tasks}

Based on clinical significance and data availability, we performed downstream evaluation on four different tasks.

\textbf{FP.} Classification task with two classes, cephalic and non-cephalic presentation.

\textbf{PL.} Classification task with two classes, anterior and posterior.

\textbf{GA.} Regression task in days.

\textbf{MP.} Classification task with two classes, single and multiple pregnancy.

We test FP, PL and GA under three different label budgets. We also test zero-shot evaluation on FP and few-shot adaptation on MP. 

\subsection{Baselines}
We compare CS-JEPA with SOTA video SSL methods VideoMAE \cite{tong2022videomae} and V-JEPA, as well as SOTA supervised baselines like \cite{Gomes22,Pokaprakarn22}. In order to ensure fair comparison, the VideoMAE model, V-JEPA model and CS-JEPA model were all pretrained on BSOU videos with exactly same data setting and compute allocation, differing only in their architectures. The V-JEPA off-the-shelf (no BSOU pretraining) model performance is also reported as V-JEPA (OTS) in the tables. \cite{Gomes22} combined MobileNetV2 \cite{sandler2018mobilenetv2} with convolutional LSTM~\cite{shi2015convlstm,hochreiter1997lstm}, while \cite{Pokaprakarn22} uses Resnet 50 \cite{he2016resnet}. For PL and MP task, there were no existing documented reproducible supervised baselines. However, VideoMAE pretrained on BSOU data and subsequently finetuned for PL and MP tasks, provided a strong baseline for those tasks. We use F1 score for classification task and MAE for regression task similar to existing literature for comparing performances. 

\subsection{Implementation Details}

All implementation were done in Pytorch \cite{paszke2019pytorch} and performed on  NVIDIA GeForce RTX 5090 GPU with bf16 mixed precision. 
 
\textbf{Self-Supervised Pretraining.} 
We utilised ViT-B/16 \cite{dosovitskiy2021vit} for all our pretraining experiments. Both
encoders are initialized from the publicly released V-JEPA~2.1 ViT-B weights \cite{murlabadia2026vjepa21} and \emph{continually pretrained} on our
ultrasound sweeps. The average video in the pretraining set contained approximately 180 frames. For each video, we divided the full sequence into 32 equal temporal segments and uniformly sampled one frame from each segment, yielding a 32-frame video. This sampling procedure was repeated three times per video to generate three distinct 32-frame videos, improving data loading efficiency while providing diverse temporal samples from the same source video.  In CS-JEPA, the within-sweep predictor consisted of 12 transformer blocks and embedding dimension of 384. The encoder is frozen for the first epoch so 
  the freshly initialized predictor and cross-sweep heads can warm up. The V-JEPA and both variance terms are active from the start,
while $\mathcal{L}_{\mathrm{align}}$ is \emph{disabled} for the first
$E_{\mathrm{warm}}{=}5$ epochs so that the memory bank fills and matures before it
is used as a target. The cross-sweep MLP predictor is a two-layer MLP with hidden dimension of 512 with a GELU activation. We set $\lambda_{\mathrm{tok}}{=}0.1$, $\lambda_{v}{=}1.0$ and $\epsilon{=}10^{-4}$. We utilised AdamW \cite{loshchilov2019adamw} optimizer ($\beta_1$ = 0.9, $\beta_2$=0.95 ) with effective batch size of 128 (base batch size 16), and base learning rate of $5 \times 10^{-5}$  with weight decay $0.04 \rightarrow 0.4$. The learning rate schedule maintained a linear  warmup over 12 epochs and then cosine annealing \cite{loshchilov2017sgdr}  to $1\times10^{-6}$. The EMA momentum followed a cosine schedule from $0.996 \rightarrow 1.0$.  We pretrained all models for 50 epochs amounting to 43,200 steps. All inputs were $224\times224\times32$ videos.

\textbf{Supervised Fine-Tuning.}
For JEPA models, we use EMA encoder for supervised finetuning. For all ViT models, every block except the last four (plus the final layer norm) was frozen, and an attentive probe with 12 heads, mlp ratio 4 and no dropout, was trained on top. Backbones had learning rate of $1\times10^{-5}$ while probe had $1\times10^{-3}$, optimised by AdamW   ($\beta_1{=}0.9$, $\beta_2{=}0.999$, weight decay $0.05$) on batch size of 16. All supervised baseline models were trained following official implementations. We trained for 30 epochs with patience of 12 for early stopping.

\section{Results and Analysis}

\subsection{Label Efficiency}

Tables~\ref{tab:fetal-presentation-patient}, \ref{tab:placenta-location-patient}, and~\ref{tab:ga-patient} report patient-level performance on D1 using 100\% (1000 labeled samples), 50\%, and 20\% of the training labels. More important than the ranking at full supervision is how each method holds up as labeled data becomes scarce.

For FP, CS-JEPA outperforms V-JEPA by 2.26 macro-F1 points with all labels, and this gap grows to 3.81 points at 20\% labels. The improvement is even larger for the clinically important non-cephalic class, where the margin increases from 2.80 to 5.96 points. Performance also degrades much more slowly: from 100\% to 20\% labels, non-cephalic F1 drops by 37.24 points for the supervised baseline, 23.32 for VideoMAE, 13.75 for V-JEPA, and only 10.59 for CS-JEPA. GA shows a similar trend. With just 20\% labels, CS-JEPA achieves 7.51 days MAE compared with 12.12 for Pokaprakarn - a 38\% reduction - while at 50\% labels it already matches or exceeds the supervised baselines trained with the full dataset.

\begin{table}[t]
\centering
{\small
\setlength{\tabcolsep}{3pt}
\begin{tabular}{lccc}
\toprule
Method & 100\% & 50\% & 20\% \\
\midrule
\citeauthor{Gomes22}$^\dagger$   & 93.99 $\pm$ 0.32 & 93.75 $\pm$ 0.56 & 88.92 $\pm$ 0.43 \\
V-JEPA (OTS)$^\dagger$      & 93.26 $\pm$ 0.34 & 92.78 $\pm$ 0.27 & 89.90 $\pm$ 0.74 \\
VideoMAE     & \underline{95.49 $\pm$ 0.28} & 94.18 $\pm$ 0.51 & 90.87 $\pm$ 0.40 \\
V-JEPA (Ours)      & 95.34 $\pm$ 0.34 & \underline{94.61 $\pm$ 0.53} & \underline{92.35 $\pm$ 0.35} \\
CS-JEPA (Ours)   & \textbf{95.65 $\pm$ 0.16} & \textbf{94.73 $\pm$ 0.50} & \textbf{93.31 $\pm$ 0.31} \\
\bottomrule
\end{tabular}}
\caption{Patient-level placenta location classification performance (Macro F1($\uparrow$), \%) across data budgets. Values are mean $\pm$ standard error (\%) over 3 seeds. \textbf{Bold} = best, \underline{underline} = second best. $\dagger$ indicates supervised models.} 
\label{tab:placenta-location-patient}
\end{table}

\begin{table}[t]
\centering
{\small
\setlength{\tabcolsep}{3pt}
\begin{tabular}{lccc}
\toprule
Method & 100\% & 50\% & 20\% \\
\midrule
\citeauthor{Gomes22}$^\dagger$        & 7.05 $\pm$ 0.09 & 10.85 $\pm$ 0.04 & 16.88 $\pm$ 0.30 \\
V-JEPA (OTS)$^\dagger$      & 8.15 $\pm$ 0.11 & 9.59 $\pm$ 0.16 & 12.16 $\pm$ 0.12 \\
\citeauthor{Pokaprakarn22}$^\dagger$  & 6.45 $\pm$ 0.05 & 9.32 $\pm$ 0.66 & 12.12 $\pm$ 0.24 \\
VideoMAE     & 6.30 $\pm$ 0.06 & \underline{7.52 $\pm$ 0.17} & 9.48 $\pm$ 0.09 \\
V-JEPA (Ours) & \underline{6.06 $\pm$ 0.07} & 7.57 $\pm$ 0.16 & \underline{8.14 $\pm$ 0.03} \\
CS-JEPA (Ours)   & \textbf{5.88 $\pm$ 0.03} & \textbf{6.42 $\pm$ 0.06} & \textbf{7.51 $\pm$ 0.10} \\
\bottomrule
\end{tabular}}
\caption{Patient-level gestational age estimation performance (MAE($\downarrow$), days) across data budgets. Values are mean $\pm$ standard error (days) over 3 seeds. \textbf{Bold} = best, \underline{underline} = second best. $\dagger$ indicates supervised models.}
\label{tab:ga-patient}
\end{table}

Placenta location reinforces CS-JEPA's strength in label scarcity. With all labels, the three pretrained methods are separated by only 0.31 macro-F1 points, suggesting the task is close to its performance ceiling. The differences emerge under limited supervision: at 20\% labels, CS-JEPA achieves 93.31 macro-F1, compared with 90.87 for VideoMAE and 88.92 for the supervised baseline. VideoMAE trails both JEPA models at 20\% labels, suggesting reconstruction-based features don't transfer well when labels are scarce.
\subsection{Cross-Domain Generalization}

Table~\ref{tab:cross-demography}
evaluates the deployment scenario: cohorts from a
different continent, acquired under different sweep counts and different
trajectories. In the zero-shot setting (D2, fetal presentation), CS-JEPA attains
90.12 macro F1 without seeing a single labeled example from the cohort, while VideoMAE falls to 79.48 and
the supervised baseline to 73.28. Specificity is uninformative here (all methods
exceed 90\%); the discriminating metric is sensitivity to non-cephalic
presentation, where CS-JEPA reaches 85.26 against 65.61 for VideoMAE and 53.33
for the supervised model. In other words, the baselines do not merely lose
performance under shift, they fail asymmetrically on the pathological class that
carries the clinical consequence.

The few-shot multiple-pregnancy results reinforce this. With a small, heavily
imbalanced training set, CS-JEPA achieves 76.93 F1 on the minority class against
61.58 for VideoMAE and 59.66 for the supervised baseline, and detects 70.37\% of
multiple pregnancies at 96.86\% specificity. Since multiple gestation
is the risky case that screening aims to flag, this
14-point sensitivity gain is a practically
significant result.

\subsection{Ablation Study}

Table~\ref{tab:ablation-lambda-align} varies the cross-sweep weight. Disabling the term recovers V-JEPA (91.96); setting
$\lambda_a{=}0.0075$, which places roughly a quarter of the shared-fork gradient
on the cross-sweep objective, gives the best result (94.22); doubling it to
0.015 pushes the share to 42.88\% and costs 1.31 points (92.91). The response is
therefore an inverted U rather than monotonic. This suggests that cross-sweep prediction is useful as a \emph{refinement} that may remove
sweep-specific nuisance from the representation, but when it dominates the
gradient it begins to suppress the within-sweep detail that the token-level
objective is responsible for learning.
In order to rule out CS-JEPA acting as a simple regularizer
rather than representation refinement, we test what happens when fake prototypes are constructed by combining sweeps from different
patients, which led to performance drop. See Table \ref{tab:ablation-pseudo}. However, it must be noted that 
even if different patients, they may still share same diagnostic labels and does not fully guarantee the conclusion reached.

\begin{table}[t]
\centering
{\small
\setlength{\tabcolsep}{8pt}
\begin{tabular}{ccc}
\toprule
$\lambda_{\text{align}}$ & Avg. gradient\ share (\%) & Macro F1 \\
\midrule
0       & --              & 91.96 $\pm$ 0.37 \\
0.0075 & 25.21 $\pm$ 3.1    & \textbf{94.22 $\pm$ 0.10} \\
0.015  & 42.88 $\pm$ 5.2    & 92.91 $\pm$ 0.24 \\
\bottomrule
\end{tabular}}
\caption{Effect of the alignment loss weight $\lambda_{\text{align}}$ on patient-level fetal presentation classification (100\% data budget).  Macro F1 (\%), higher is better ($\uparrow$); \textbf{bold} = best.}
\label{tab:ablation-lambda-align}
\end{table}

\begin{table}[t]
\centering
{\small
\setlength{\tabcolsep}{8pt}
\begin{tabular}{lcc}
\toprule
Model & Patient prototype & Macro F1 \\
\midrule
V-JEPA           & --    & 91.96 $\pm$ 0.37 \\
CS-JEPA (pseudo) & Fake  & 91.80 $\pm$ 0.63 \\
CS-JEPA          & True  & \textbf{94.22 $\pm$ 0.10} \\
\bottomrule
\end{tabular}}
\caption{CS-JEPA (pseudo) results when the grouped sweeps no longer image the same fetus. Patient-level fetal presentation performance, 100\% data budget; Macro F1 (\%), higher is better ($\uparrow$); \textbf{bold} = best.}
\label{tab:ablation-pseudo}
\end{table}

\section{Discussion and Conclusion}

We addressed the two obstacles that keep BSOU models from scaling: dependence on expert annotation, and brittleness
when deployment settings keep changing. Large-scale V-JEPA pretraining
addresses both to some extent, and CS-JEPA's cross-sweep objective improves on it
consistently, with the largest margins under scarce labels and
distribution shift. 
Some limitations remain. Our cross-domain evidence only covers two cohorts and two
tasks. Sweeps of the same study also share session-level cues, which the objective may exploit alongside anatomy. The prototype is a simple unweighted mean. We
also do not test whether gains persist at ViT-L scale.  Nonetheless, the results
suggest that acquisition protocol structure is itself an exploitable
self-supervisory signal, and that doing so is a practical route to obstetric AI
that transfers to where it is needed.

\section*{Ethical Statement}
All private datasets were collected under approval from the respective national or university ethics review boards, with written informed consent from participants, and were de-identified at each site before transfer. Dataset metadata including device info is available in our code repository. CS-JEPA is a research model, not a validated clinical tool: it requires prospective validation and regulatory approval before use in care.
\section*{Acknowledgments}
This work was supported by the International Development Research Centre (IDRC) and the Foreign, Commonwealth and Development Office (FCDO) under Grant No. 110553001, and the Gates Foundation under Grant No. INV-059090. We thank Pradeep Raj Regmi and Ranjana Koirala for their support and for insights that have shaped how we approach this work.


\bibliography{refs}

\begin{thebibliography}{33}
\providecommand{\natexlab}[1]{#1}

\bibitem[{Abrokwa et~al.(2022)Abrokwa, Ruby, Heuvelings, and
  B{\'e}lard}]{Abrokwa22}
Abrokwa, S.~K.; Ruby, L.~C.; Heuvelings, C.~C.; and B{\'e}lard, S. 2022.
\newblock Task Shifting for Point of Care Ultrasound in Primary Healthcare in
  Low- and Middle-Income Countries---A Systematic Review.
\newblock \emph{eClinicalMedicine}, 45: 101333.

\bibitem[{Akumu et~al.(2025)Akumu, Elbatel, Campello, Osuala, Martin-Isla,
  Valenzuela, Li, Khanal, and Lekadir}]{Akumu25}
Akumu, T.; Elbatel, M.; Campello, V.~M.; Osuala, R.; Martin-Isla, C.;
  Valenzuela, I.; Li, X.; Khanal, B.; and Lekadir, K. 2025.
\newblock Adaptive Frame Selection for Gestational Age Estimation from Blind
  Sweep Fetal Ultrasound Videos.
\newblock In \emph{Medical Image Computing and Computer Assisted Intervention
  --- {MICCAI} 2025}, volume 15973 of \emph{Lecture Notes in Computer Science},
  3--12. Cham: Springer Nature Switzerland.

\bibitem[{Assran et~al.(2023)Assran, Duval, Misra, Bojanowski, Vincent, Rabbat,
  LeCun, and Ballas}]{assran2023ijepa}
Assran, M.; Duval, Q.; Misra, I.; Bojanowski, P.; Vincent, P.; Rabbat, M.;
  LeCun, Y.; and Ballas, N. 2023.
\newblock Self-Supervised Learning from Images with a Joint-Embedding
  Predictive Architecture.
\newblock In \emph{Proceedings of the {IEEE/CVF} Conference on Computer Vision
  and Pattern Recognition {(CVPR)}}, 15619--15629.

\bibitem[{Azizi et~al.(2021)Azizi, Mustafa, Ryan, Beaver, Freyberg, Deaton,
  Loh, Karthikesalingam, Kornblith, Chen et~al.}]{azizi2021big}
Azizi, S.; Mustafa, B.; Ryan, F.; Beaver, Z.; Freyberg, J.; Deaton, J.; Loh,
  A.; Karthikesalingam, A.; Kornblith, S.; Chen, T.; et~al. 2021.
\newblock Big Self-Supervised Models Advance Medical Image Classification.
\newblock In \emph{Proceedings of the IEEE/CVF International Conference on
  Computer Vision (ICCV)}, 3478--3488.

\bibitem[{Bardes et~al.(2024)Bardes, Garrido, Ponce, Chen, Rabbat, LeCun,
  Assran, and Ballas}]{bardes2024vjepa}
Bardes, A.; Garrido, Q.; Ponce, J.; Chen, X.; Rabbat, M.; LeCun, Y.; Assran,
  M.; and Ballas, N. 2024.
\newblock Revisiting Feature Prediction for Learning Visual Representations
  from Video.
\newblock arXiv:2404.08471.

\bibitem[{Bardes, Ponce, and LeCun(2022)}]{bardes2022vicreg}
Bardes, A.; Ponce, J.; and LeCun, Y. 2022.
\newblock {VICReg}: Variance-Invariance-Covariance Regularization for
  Self-Supervised Learning.
\newblock In \emph{International Conference on Learning Representations}.

\bibitem[{Bhandari et~al.(2026)Bhandari, Poudel, Luitel, Acharya, Ghimire,
  Wellman, Koepsell, Regmi, and Khanal}]{pmlr-v315-bhandari26a}
Bhandari, P.; Poudel, K.; Luitel, N.; Acharya, B.; Ghimire, A.; Wellman, T.;
  Koepsell, K.; Regmi, P.~R.; and Khanal, B. 2026.
\newblock Automated Quality Assessment of Blind Sweep Obstetric Ultrasound for
  Improved Diagnosis.
\newblock In \emph{Proceedings of the 9th International Conference on Medical
  Imaging with Deep Learning}, volume 315 of \emph{Proceedings of Machine
  Learning Research}, 2987--2997. PMLR.

\bibitem[{Britton et~al.(2019)Britton, Miller, Safadi, Siegel, Levine, and
  McCurdy}]{Britton19}
Britton, N.; Miller, M.~A.; Safadi, S.; Siegel, A.; Levine, A.~R.; and McCurdy,
  M.~T. 2019.
\newblock Tele-Ultrasound in Resource-Limited Settings: A Systematic Review.
\newblock \emph{Frontiers in Public Health}, 7: 244.

\bibitem[{DeStigter et~al.(2011)DeStigter, Morey, Garra, Rielly, Anderson,
  Kawooya, Matovu, and Miele}]{DeStigter11}
DeStigter, K.~K.; Morey, G.~E.; Garra, B.~S.; Rielly, M.~R.; Anderson, M.~E.;
  Kawooya, M.~G.; Matovu, A.; and Miele, F.~R. 2011.
\newblock Low-Cost Teleradiology for Rural Ultrasound.
\newblock In \emph{Proceedings of the 2011 {IEEE} Global Humanitarian
  Technology Conference {(GHTC 2011)}}, 290--295. Seattle, WA: IEEE.

\bibitem[{Dosovitskiy et~al.(2021)Dosovitskiy, Beyer, Kolesnikov, Weissenborn,
  Zhai, Unterthiner, Dehghani, Minderer, Heigold, Gelly, Uszkoreit, and
  Houlsby}]{dosovitskiy2021vit}
Dosovitskiy, A.; Beyer, L.; Kolesnikov, A.; Weissenborn, D.; Zhai, X.;
  Unterthiner, T.; Dehghani, M.; Minderer, M.; Heigold, G.; Gelly, S.;
  Uszkoreit, J.; and Houlsby, N. 2021.
\newblock An Image is Worth 16x16 Words: Transformers for Image Recognition at
  Scale.
\newblock In \emph{International Conference on Learning Representations}.

\bibitem[{Ellis et~al.(2026)Ellis, Mendel, Bulpitt, Parsa, Byrne, and
  Ali}]{ellis2026self}
Ellis, E.; Mendel, R.; Bulpitt, A.; Parsa, N.; Byrne, M.~F.; and Ali, S. 2026.
\newblock Self-Supervised Ultrasound-Video Segmentation with Feature Prediction
  and {3D} Localised Loss.
\newblock In \emph{Medical Imaging 2026: Image Processing}, volume 13925 of
  \emph{Proceedings of {SPIE}}, 319--326. Bellingham, WA: SPIE.

\bibitem[{Gleed et~al.(2023)Gleed, Chen, Jackman, Mishra, Chandramohan, Self,
  Bhatnagar, Papageorghiou, and Noble}]{Gleed23}
Gleed, A.~D.; Chen, Q.; Jackman, J.; Mishra, D.; Chandramohan, V.; Self, A.;
  Bhatnagar, S.; Papageorghiou, A.~T.; and Noble, J.~A. 2023.
\newblock Automatic Image Guidance for Assessment of Placenta Location in
  Ultrasound Video Sweeps.
\newblock \emph{Ultrasound in Medicine \& Biology}, 49(1): 106--121.

\bibitem[{Gomes et~al.(2022)Gomes, Vwalika, Lee, Willis, Sieniek, Price, Chen,
  Kasaro, Taylor, Stringer, McKinney, Sindano, Dahl, Goodnight, Gilmer, Chi,
  Lau, Spitz, Saensuksopa, Liu, Tiyasirichokchai, Wong, Pilgrim, Uddin,
  Corrado, Peng, Chou, Tse, Stringer, and Shetty}]{Gomes22}
Gomes, R.~G.; Vwalika, B.; Lee, C.; Willis, A.; Sieniek, M.; Price, J.~T.;
  Chen, C.; Kasaro, M.~P.; Taylor, J.~A.; Stringer, E.~M.; McKinney, S.~M.;
  Sindano, N.; Dahl, G.~E.; Goodnight, W., III; Gilmer, J.; Chi, B.~H.; Lau,
  C.; Spitz, T.; Saensuksopa, T.; Liu, K.; Tiyasirichokchai, T.; Wong, J.;
  Pilgrim, R.; Uddin, A.; Corrado, G.; Peng, L.; Chou, K.; Tse, D.; Stringer,
  J. S.~A.; and Shetty, S. 2022.
\newblock A Mobile-Optimized Artificial Intelligence System for Gestational Age
  and Fetal Malpresentation Assessment.
\newblock \emph{Communications Medicine}, 2: 128.

\bibitem[{Grill et~al.(2020)Grill, Strub, Altch{\'e}, Tallec, Richemond,
  Buchatskaya, Doersch, Avila~Pires, Guo, Gheshlaghi~Azar
  et~al.}]{grill2020bootstrap}
Grill, J.-B.; Strub, F.; Altch{\'e}, F.; Tallec, C.; Richemond, P.;
  Buchatskaya, E.; Doersch, C.; Avila~Pires, B.; Guo, Z.; Gheshlaghi~Azar, M.;
  et~al. 2020.
\newblock Bootstrap Your Own Latent: A New Approach to Self-Supervised
  Learning.
\newblock In \emph{Advances in Neural Information Processing Systems},
  volume~33, 21271--21284.

\bibitem[{He et~al.(2016)He, Zhang, Ren, and Sun}]{he2016resnet}
He, K.; Zhang, X.; Ren, S.; and Sun, J. 2016.
\newblock Deep Residual Learning for Image Recognition.
\newblock In \emph{Proceedings of the {IEEE} Conference on Computer Vision and
  Pattern Recognition {(CVPR)}}, 770--778.

\bibitem[{Hochreiter and Schmidhuber(1997)}]{hochreiter1997lstm}
Hochreiter, S.; and Schmidhuber, J. 1997.
\newblock Long Short-Term Memory.
\newblock \emph{Neural Computation}, 9(8): 1735--1780.

\bibitem[{LeCun(2022)}]{lecun2022path}
LeCun, Y. 2022.
\newblock A Path Towards Autonomous Machine Intelligence, Version 0.9.2,
  2022-06-27.
\newblock Working paper, OpenReview.
\newblock \url{https://openreview.net/forum?id=BZ5a1r-kVsf}.

\bibitem[{Loshchilov and Hutter(2017)}]{loshchilov2017sgdr}
Loshchilov, I.; and Hutter, F. 2017.
\newblock {SGDR}: Stochastic Gradient Descent with Warm Restarts.
\newblock In \emph{International Conference on Learning Representations}.

\bibitem[{Loshchilov and Hutter(2019)}]{loshchilov2019adamw}
Loshchilov, I.; and Hutter, F. 2019.
\newblock Decoupled Weight Decay Regularization.
\newblock In \emph{International Conference on Learning Representations}.

\bibitem[{Munim et~al.(2026)Munim, Fallahpour, Szasz, Attarpour, Jiang,
  Sooriyakanthan, Sooriyakanthan, Whitney, Slivnick, Rubin, Tsang, and
  Wang}]{munim2026echojepalatentpredictivefoundation}
Munim, A.; Fallahpour, A.; Szasz, T.; Attarpour, A.; Jiang, R.; Sooriyakanthan,
  B.; Sooriyakanthan, M.; Whitney, H.; Slivnick, J.; Rubin, B.; Tsang, W.; and
  Wang, B. 2026.
\newblock EchoJEPA: A Latent Predictive Foundation Model for Echocardiography.
\newblock arXiv:2602.02603.

\bibitem[{Mur-Labadia et~al.(2026)Mur-Labadia, Muckley, Bar, Assran, Sinha,
  Rabbat, LeCun, Ballas, and Bardes}]{murlabadia2026vjepa21}
Mur-Labadia, L.; Muckley, M.; Bar, A.; Assran, M.; Sinha, K.; Rabbat, M.;
  LeCun, Y.; Ballas, N.; and Bardes, A. 2026.
\newblock {V-JEPA} 2.1: Unlocking Dense Features in Video Self-Supervised
  Learning.
\newblock arXiv:2603.14482.

\bibitem[{Paszke et~al.(2019)Paszke, Gross, Massa, Lerer, Bradbury, Chanan,
  Killeen, Lin, Gimelshein, Antiga, Desmaison, K{\"o}pf, Yang, DeVito, Raison,
  Tejani, Chilamkurthy, Steiner, Fang, Bai, and Chintala}]{paszke2019pytorch}
Paszke, A.; Gross, S.; Massa, F.; Lerer, A.; Bradbury, J.; Chanan, G.; Killeen,
  T.; Lin, Z.; Gimelshein, N.; Antiga, L.; Desmaison, A.; K{\"o}pf, A.; Yang,
  E.; DeVito, Z.; Raison, M.; Tejani, A.; Chilamkurthy, S.; Steiner, B.; Fang,
  L.; Bai, J.; and Chintala, S. 2019.
\newblock {PyTorch}: An Imperative Style, High-Performance Deep Learning
  Library.
\newblock In \emph{Advances in Neural Information Processing Systems},
  volume~32, 8024--8035.

\bibitem[{Pokaprakarn et~al.(2022)Pokaprakarn, Prieto, Price, Kasaro, Sindano,
  Shah, Peterson, Akapelwa, Kapilya, Sebasti{\~a}o, Goodnight, Stringer,
  Freeman, Montoya, Chi, Rouse, Cole, Vwalika, Kosorok, and
  Stringer}]{Pokaprakarn22}
Pokaprakarn, T.; Prieto, J.~C.; Price, J.~T.; Kasaro, M.~P.; Sindano, N.; Shah,
  H.~R.; Peterson, M.; Akapelwa, M.~M.; Kapilya, F.~M.; Sebasti{\~a}o, Y.~V.;
  Goodnight, W.; Stringer, E.~M.; Freeman, B.~L.; Montoya, L.~M.; Chi, B.~H.;
  Rouse, D.~J.; Cole, S.~R.; Vwalika, B.; Kosorok, M.~R.; and Stringer, J.
  S.~A. 2022.
\newblock {AI} Estimation of Gestational Age from Blind Ultrasound Sweeps in
  Low-Resource Settings.
\newblock \emph{NEJM Evidence}, 1(5): EVIDoa2100058.

\bibitem[{Radhachandran et~al.(2026)Radhachandran, Ivezi{\'c}, Athreya,
  Anilkumar, Arnold, and Speier}]{radhachandran2026usjepa}
Radhachandran, A.; Ivezi{\'c}, V.; Athreya, S.; Anilkumar, R.; Arnold, C.~W.;
  and Speier, W. 2026.
\newblock {US-JEPA}: A Joint Embedding Predictive Architecture for Medical
  Ultrasound.
\newblock arXiv:2602.19322.

\bibitem[{Sandler et~al.(2018)Sandler, Howard, Zhu, Zhmoginov, and
  Chen}]{sandler2018mobilenetv2}
Sandler, M.; Howard, A.; Zhu, M.; Zhmoginov, A.; and Chen, L.-C. 2018.
\newblock {MobileNetV2}: Inverted Residuals and Linear Bottlenecks.
\newblock In \emph{Proceedings of the {IEEE} Conference on Computer Vision and
  Pattern Recognition {(CVPR)}}, 4510--4520.

\bibitem[{Schilpzand et~al.(2022)Schilpzand, Neff, van Dillen, van Ginneken,
  Heskes, de~Korte, and van~den Heuvel}]{Schilpzand22}
Schilpzand, M.; Neff, C.; van Dillen, J.; van Ginneken, B.; Heskes, T.;
  de~Korte, C.; and van~den Heuvel, T. 2022.
\newblock Automatic Placenta Localization from Ultrasound Imaging in a
  Resource-Limited Setting Using a Predefined Ultrasound Acquisition Protocol
  and Deep Learning.
\newblock \emph{Ultrasound in Medicine \& Biology}, 48(4): 663--674.

\bibitem[{Self et~al.(2022)Self, Chen, Desiraju, Dhariwal, Gleed, Mishra,
  Thiruvengadam, Chandramohan, Craik, Wilden, Khurana, {{The CALOPUS Study
  Group}}, Bhatnagar, Papageorghiou, and Noble}]{Self22}
Self, A.; Chen, Q.; Desiraju, B.~K.; Dhariwal, S.; Gleed, A.~D.; Mishra, D.;
  Thiruvengadam, R.; Chandramohan, V.; Craik, R.; Wilden, E.; Khurana, A.;
  {{The CALOPUS Study Group}}; Bhatnagar, S.; Papageorghiou, A.~T.; and Noble,
  J.~A. 2022.
\newblock Developing Clinical Artificial Intelligence for Obstetric Ultrasound
  to Improve Access in Underserved Regions: Protocol for a Computer-Assisted
  Low-Cost Point-of-Care {UltraSound} {(CALOPUS)} Study.
\newblock \emph{JMIR Research Protocols}, 11(9): e37374.

\bibitem[{Shi et~al.(2015)Shi, Chen, Wang, Yeung, Wong, and
  Woo}]{shi2015convlstm}
Shi, X.; Chen, Z.; Wang, H.; Yeung, D.-Y.; Wong, W.-k.; and Woo, W.-c. 2015.
\newblock Convolutional {LSTM} Network: A Machine Learning Approach for
  Precipitation Nowcasting.
\newblock In \emph{Advances in Neural Information Processing Systems},
  volume~28, 802--810.

\bibitem[{Tong et~al.(2022)Tong, Song, Wang, and Wang}]{tong2022videomae}
Tong, Z.; Song, Y.; Wang, J.; and Wang, L. 2022.
\newblock {VideoMAE}: Masked Autoencoders are Data-Efficient Learners for
  Self-Supervised Video Pre-Training.
\newblock In \emph{Advances in Neural Information Processing Systems},
  volume~35, 10078--10093.

\bibitem[{van~den Heuvel et~al.(2019)van~den Heuvel, Petros, Santini, de~Korte,
  and van Ginneken}]{vandenHeuvel19}
van~den Heuvel, T. L.~A.; Petros, H.; Santini, S.; de~Korte, C.~L.; and van
  Ginneken, B. 2019.
\newblock Automated Fetal Head Detection and Circumference Estimation from
  Free-Hand Ultrasound Sweeps Using Deep Learning in Resource-Limited
  Countries.
\newblock \emph{Ultrasound in Medicine \& Biology}, 45(3): 773--785.

\bibitem[{Vu et~al.(2021)Vu, Wang, Balachandar, Liu, Ng, and
  Rajpurkar}]{vu2021medaug}
Vu, Y. N.~T.; Wang, R.; Balachandar, N.; Liu, C.; Ng, A.~Y.; and Rajpurkar, P.
  2021.
\newblock {MedAug}: Contrastive Learning Leveraging Patient Metadata Improves
  Representations for Chest {X}-ray Interpretation.
\newblock In \emph{Proceedings of the 6th Machine Learning for Healthcare
  Conference}, volume 149 of \emph{Proceedings of Machine Learning Research},
  755--769. PMLR.

\bibitem[{Wiafe, Odoi, and Dassah(2011)}]{Wiafe11}
Wiafe, Y.~A.; Odoi, A.~T.; and Dassah, E.~T. 2011.
\newblock The Role of Obstetric Ultrasound in Reducing Maternal and Perinatal
  Mortality.
\newblock In Minin, I.~V.; and Minin, O.~V., eds., \emph{Ultrasound Imaging ---
  Medical Applications}, 207--234. Rijeka, Croatia: InTech.

\bibitem[{{World Health Organization}(2025)}]{WHO2025maternal}
{World Health Organization}. 2025.
\newblock Trends in Maternal Mortality 2000 to 2023: Estimates by {WHO},
  {UNICEF}, {UNFPA}, {World Bank Group} and {UNDESA/Population Division}.
\newblock Technical report, World Health Organization, Geneva.
\newblock \url{https://www.who.int/publications/i/item/9789240108462}.

\end{thebibliography}

\clearpage
\appendix
\setcounter{secnumdepth}{1} 

\section{Cone Mask Extraction}
\label{sec:cone-mask}
\begin{figure}[!ht]
\centering
\includegraphics[width=\columnwidth]{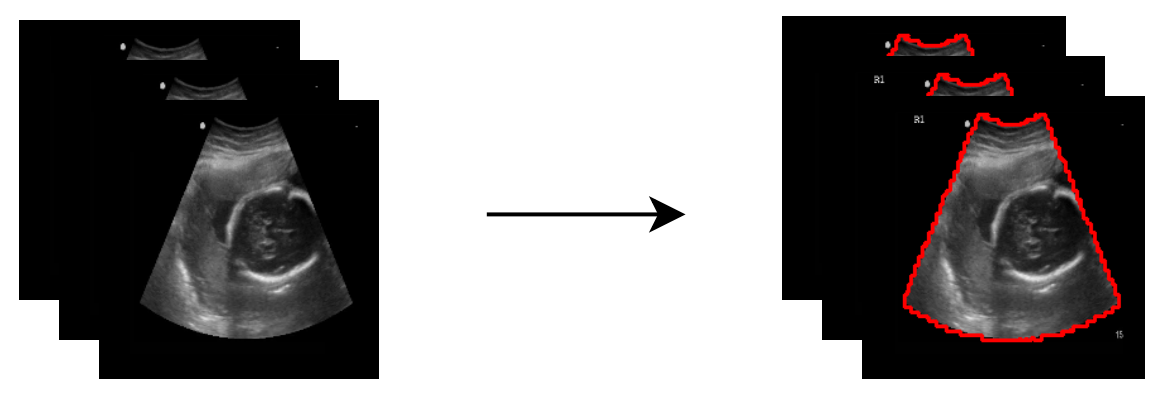}
\caption{Cone mask extraction. \emph{Left}: raw frames with the ultrasound cone and dark background.
\emph{Right}: frames after masking, retaining only cone region.}
\label{fig:cone-mask}
\end{figure}

Figure~\ref{fig:cone-mask} shows cone mask for the ultrasound fan.
Cone-aware masking requires a binary \emph{in-cone} mask marking which image
region lies inside the ultrasound fan. We obtain
the cone automatically from the pixel data alone. See Algorithm~\ref{alg:cone}.

\begin{algorithm}[!ht]
\caption{Cone Mask Extraction by Randomized Pairwise Differencing}
\label{alg:cone}
\raggedright
\textbf{Input}: Video sequence $V = (V_1, \dots, V_N)$ of $N$ grayscale frames, where $V_n \in [0, 255]^{H \times W}$\\
\textbf{Parameters}: Maximum pair budget $P_{\max} = 500$; intensity difference threshold $\epsilon = 1$\\
\textbf{Output}: Binary cumulative motion mask $M \in \{0, 1\}^{H \times W}$
\begin{algorithmic}[1]
\STATE Initialize binary mask $M \leftarrow \mathbf{0}^{H \times W}$
\STATE Determine pair count $P \leftarrow \min \left( P_{\max},\ \frac{N(N-1)}{2} \right)$
\STATE Let $\mathcal{S} = \{(i,j) \mid 1 \le i < j \le N\}$ be the set of all unique frame pairs
\STATE Sample a subset of pairs $\mathcal{P} \subseteq \mathcal{S}$ of size $P$ uniformly at random
\FOR{\textbf{each} pair $(i,j) \in \mathcal{P}$}
    \STATE Cast frames to floating-point to prevent integer underflow: $\tilde{V}_i, \tilde{V}_j \leftarrow \text{float}(V_i), \text{float}(V_j)$
    \STATE Compute absolute pixel-wise difference: ${D \leftarrow |\tilde{V}_i - \tilde{V}_j|}$
    \STATE Update mask via element-wise logical OR: ${M \leftarrow M \lor (D > \epsilon)}$
\ENDFOR
\STATE \textbf{return} $M$
\end{algorithmic}
\end{algorithm}

\newpage 
\section{Effect of Mask Block Size}
\label{sec:ablation-mask-size}
Within each temporal segment, cone-aware masking places one larger and one
smaller rectangular block, whose areas are drawn as fractions of the token grid
from the ranges $[x,y]$ and $[a,b]$ respectively. Table~\ref{tab:ablation-mask-size} compares our main paper setting
against one in which both ranges are doubled.

\begin{table}[!ht]
\centering
{\small
\setlength{\tabcolsep}{5pt}
\begin{tabular}{ccc}
\toprule
\multicolumn{2}{c}{Block size range} & \\
\cmidrule(lr){1-2}
Larger $[x,y]$ & Smaller $[a,b]$ & Macro F1 \\
\midrule
$[0.2,0.3]$ & $[0.06,0.1]$ & \textbf{94.22 $\pm$ 0.10} \\
$[0.4,0.6]$ & $[0.12,0.2]$ & 92.94 $\pm$ 0.15 \\
\bottomrule
\end{tabular}}
\caption{Effect of mask size on patient-level fetal presentation classification (100\% data budget). Mask size is defined by the larger block size range $[x,y]$ and the smaller block size range $[a,b]$. Macro F1 (\%, $\uparrow$); \textbf{bold} = best.}
\label{tab:ablation-mask-size}
\end{table}

\section{Plain V-JEPA and Masking Ablations}
\label{sec:ablation-masking}
Table~\ref{tab:ablation-masking} reports plain V-JEPA and masking ablations. TM = Temporal Masking, CA = Cone-Aware masking (both are ultrasound-specific adaptations). All models were pretrained on FAMLI and finetuned on the D1 labeled set.

\begin{table}[!ht]
\centering
{\small
\setlength{\tabcolsep}{3pt}
\begin{tabular}{lcccc}
\toprule
Model & TM & CA & Cross-Sweep & Macro F1 on D2 \\
\midrule
V-JEPA (Baseline) & --         & --         & --         & 84.70 $\pm$ 0.22 \\
V-JEPA + TM       & \checkmark & --         & --         & 85.08 $\pm$ 0.49 \\
V-JEPA + TM + CA  & \checkmark & \checkmark & --         & \underline{87.00 $\pm$ 0.38} \\
CS-JEPA           & \checkmark & \checkmark & \checkmark & \textbf{90.12 $\pm$ 0.44} \\
\bottomrule
\end{tabular}}
\caption{Plain V-JEPA and masking ablations. TM = Temporal Masking, CA = Cone-Aware masking. All models were pretrained on FAMLI and finetuned on the D1 labeled set; evaluation on D2 fetal presentation. Macro F1 (\%, $\uparrow$), mean $\pm$ standard error over 3 seeds. \textbf{Bold} = best, \underline{underline} = second best.}
\label{tab:ablation-masking}
\end{table}

\twocolumn[{%
\section{Trimester-Breakdown on Gestational Age Estimation}
\vspace{3pt}
\begin{center}
\setlength{\tabcolsep}{5pt}
\begin{tabular}{@{}llcccccc@{}}
\toprule
\textbf{Budget} & \textbf{Metric} & \textbf{\citeauthor{Gomes22}} & \textbf{\citeauthor{Pokaprakarn22}} & \textbf{VideoMAE} & \textbf{V-JEPA (OTS)} & \textbf{V-JEPA} & \textbf{CS-JEPA} \\
\midrule
\multirow{3}{*}{100\%}
 & MAE (days)    & 7.05 $\pm$ 0.09 & 6.45 $\pm$ 0.05 & 6.30 $\pm$ 0.06 & 8.15 $\pm$ 0.11 & \underline{6.06 $\pm$ 0.07} & \textbf{5.88 $\pm$ 0.03} \\
 & MAE T2 (days) & 6.16 $\pm$ 0.01 & 5.60 $\pm$ 0.09 & 5.86 $\pm$ 0.13 & 7.78 $\pm$ 0.15 & \underline{5.21 $\pm$ 0.08} & \textbf{4.84 $\pm$ 0.07} \\
 & MAE T3 (days) & 7.69 $\pm$ 0.16 & 7.14 $\pm$ 0.05 & \textbf{6.64 $\pm$ 0.05} & 8.45 $\pm$ 0.08 & 6.81 $\pm$ 0.10 & \underline{6.80 $\pm$ 0.01} \\
\midrule
\multirow{3}{*}{50\%}
 & MAE (days)    & 10.85 $\pm$ 0.04 & 9.32 $\pm$ 0.66 & \underline{7.52 $\pm$ 0.17} & 9.59 $\pm$ 0.16 & 7.57 $\pm$ 0.16 & \textbf{6.42 $\pm$ 0.06} \\
 & MAE T2 (days) & 11.35 $\pm$ 0.32 & 8.97 $\pm$ 0.72 & 7.62 $\pm$ 0.30 & 9.44 $\pm$ 0.23 & \underline{7.18 $\pm$ 0.26} & \textbf{5.97 $\pm$ 0.07} \\
 & MAE T3 (days) & 10.21 $\pm$ 0.38 & 9.52 $\pm$ 0.58 & \underline{7.33 $\pm$ 0.03} & 9.59 $\pm$ 0.07 & 7.93 $\pm$ 0.17 & \textbf{6.83 $\pm$ 0.05} \\
\midrule
\multirow{3}{*}{20\%}
 & MAE (days)    & 16.88 $\pm$ 0.30 & 12.12 $\pm$ 0.24 & 9.48 $\pm$ 0.09 & 12.16 $\pm$ 0.12 & \underline{8.14 $\pm$ 0.03} & \textbf{7.51 $\pm$ 0.10} \\
 & MAE T2 (days) & 18.52 $\pm$ 0.25 & 12.63 $\pm$ 0.39 & 9.78 $\pm$ 0.28 & 12.58 $\pm$ 0.20 & \underline{7.66 $\pm$ 0.06} & \textbf{6.28 $\pm$ 0.13} \\
 & MAE T3 (days) & 14.77 $\pm$ 0.30 & 11.10 $\pm$ 0.06 & 8.94 $\pm$ 0.21 & 11.49 $\pm$ 0.41 & \textbf{8.39 $\pm$ 0.08} & \underline{8.55 $\pm$ 0.08} \\
\bottomrule
\end{tabular}
\captionof{table}{\textbf{Trimester-wise breakdown }of Patient-level gestational age estimation across label budgets. Metric is mean absolute error in days ($\downarrow$); T2/T3 denote second/third trimester. Values are mean $\pm$ standard error over runs. \textbf{Bold} = best, \underline{underline} = second best.}
\label{tab:ga-results}
\end{center}
\vspace{1em}
}]

\noindent Table \ref{tab:ga-results} shows trimester-wise Mean Absolute Error (MAE) for \cite{Gomes22,tong2022videomae,Pokaprakarn22,murlabadia2026vjepa21} and CS-JEPA.

\end{document}